# Fusion.BiTab: Scalable Integration of Bi-dimensional Tables

Gyanendra Shrestha[†]
Florida State University
Tallahassee, Florida, USA

Sai Ganesh Akula[†]
Florida State University
Tallahassee, Florida, USA

Todor Ivanov[†]
Florida State University
Tallahassee, Florida, USA

Anna Pyayt
University of South Florida
Tampa, Florida, USA

Michael Gubanov
Florida State University
Tallahassee, Florida, USA

## Abstract

Data Fusion, a fundamental challenge in Data Management, aims to reconcile heterogeneous information representations across data sources to enable unified access to both schema-level and instance-level data. Traditional approaches are typically tailored to specific domains, supervised, and limited in scalability. In contrast, LLMs provide a domain-independent, unsupervised alternative, however, being much less accurate on complex (semi-)structured data compared to text. Here, we introduce Fusion.BiTab, a novel, scalable, domain-independent LLM-based Data Fusion system for both relational and Bi-dimensional tables. By combining novel Fusion Operators with an AI-driven multi-objective (accuracy, cost, or latency) Fusion Optimizer, the system mitigates LLM-induced hallucinations and achieves high accuracy even on large Bi-dimensional tables leveraging a novel partitioning optimization. We evaluate Fusion.BiTab on seven large-scale datasets, demonstrating up to a 55.24% improvement in F1 over vanilla LLMs on key downstream tasks, including Instance-level Merge, and up to a 41.9% improvement in schema matching F1 over state-of-the-art (SOTA) systems.

## 1 Introduction

Integrating heterogeneous schemas and data instances, also known as Data Fusion, is a fundamental and enduring problem in Data Management [6]. It couples three hard subproblems: *schema matching* and *merging*, which align and merge schemas, and *instance-level fusion*, which reconciles actual data values [8, 17]. All three become substantially harder when the inputs are not relational [13], but *Bi-dimensional tables* [34, 75]. Unlike relational tables, which encode metadata (*attributes*) in a single header, Bi-dimensional tables organize metadata along both dimensions: rows (Horizontal Metadata, HMD) and columns (Vertical Metadata, VMD), and each cell is identified by the intersection of a row and a column (Figure 1(a), Definition 1). Such tables are ubiquitous in scientific, medical, financial, and government crime/census reports [23, 93, 95], yet their two-dimensional hierarchy cannot be accurately represented in a relational schema without loss: “flattening” collapses parent–child metadata relationships into independent columns, discarding the hierarchical grouping semantics [34, 75]. Existing Data Fusion systems, both classical [46, 55, 68, 101] and LLM-based [51, 63], target relational schemas and lack native support for Bi-dimensional tables, so they often fail to correctly capture hierarchy, align metadata across dimensions, and fully preserve data during fusion.

Consider two Bi-dimensional tables in Figure 1(a), reporting outcomes for a cohort of 35 patients. Table 1 ($S_1$) and Table 2 ($S_2$) differ in both VMD and HMD; $S_2$ uses different terminology for VMD attributes (e.g., "*Age, y*" vs. "*Age, years*"), introduces additional attributes (e.g., *BMI* ($kg/m^2$)), and contains different HMD attributes at corresponding hierarchy levels. The goal is to fuse $S_1$ and $S_2$ into a merged table $S_3$ that (1) aligns semantically equivalent attributes ("*Age, y*" $\equiv$ "*Age, years*"); (2) preserves non-overlapping attributes (*BMI, HR, With anticoagulants*) without data loss; (3) maintains the two-dimensional hierarchy; and (4) correctly populates every cell. This exposes three challenges unique to Bi-dimensional fusion. Structural heterogeneity ($C_1$): the tables differ in HMD/VMD depth, grouping, and naming, so fusion requires structure-aware alignment across hierarchy levels, not merely attribute-level matching. Semantic ambiguity ($C_2$): clinically related but distinct attributes (e.g., *Bleeding* vs. *With anticoagulants*; *Grade 4* vs. *Grade 5*) must not be conflated; fusion must distinguish true equivalence from co-occurrence or scale relatedness. Scale and completeness ($C_3$): large HMD/VMD hierarchies induce dense cell grids that instance-level fusion must fully populate while preserving values from both sources, including non-overlapping ones.

Classical information integration systems [1, 20, 27–29, 39, 46, 55, 73, 78, 81, 88, 101, 106] excel at schema alignment and entity resolution, but are designed for relational schemas. They lack native support to represent, match, or merge Bi-dimensional structures, provide no unified end-to-end instance-level fusion, and typically require substantial supervision and domain expertise that limits scalability across domains and heterogeneous data sources. Recent AI advances have led to general-purpose, domain-agnostic

[†]All 3 co-authors - equal contribution

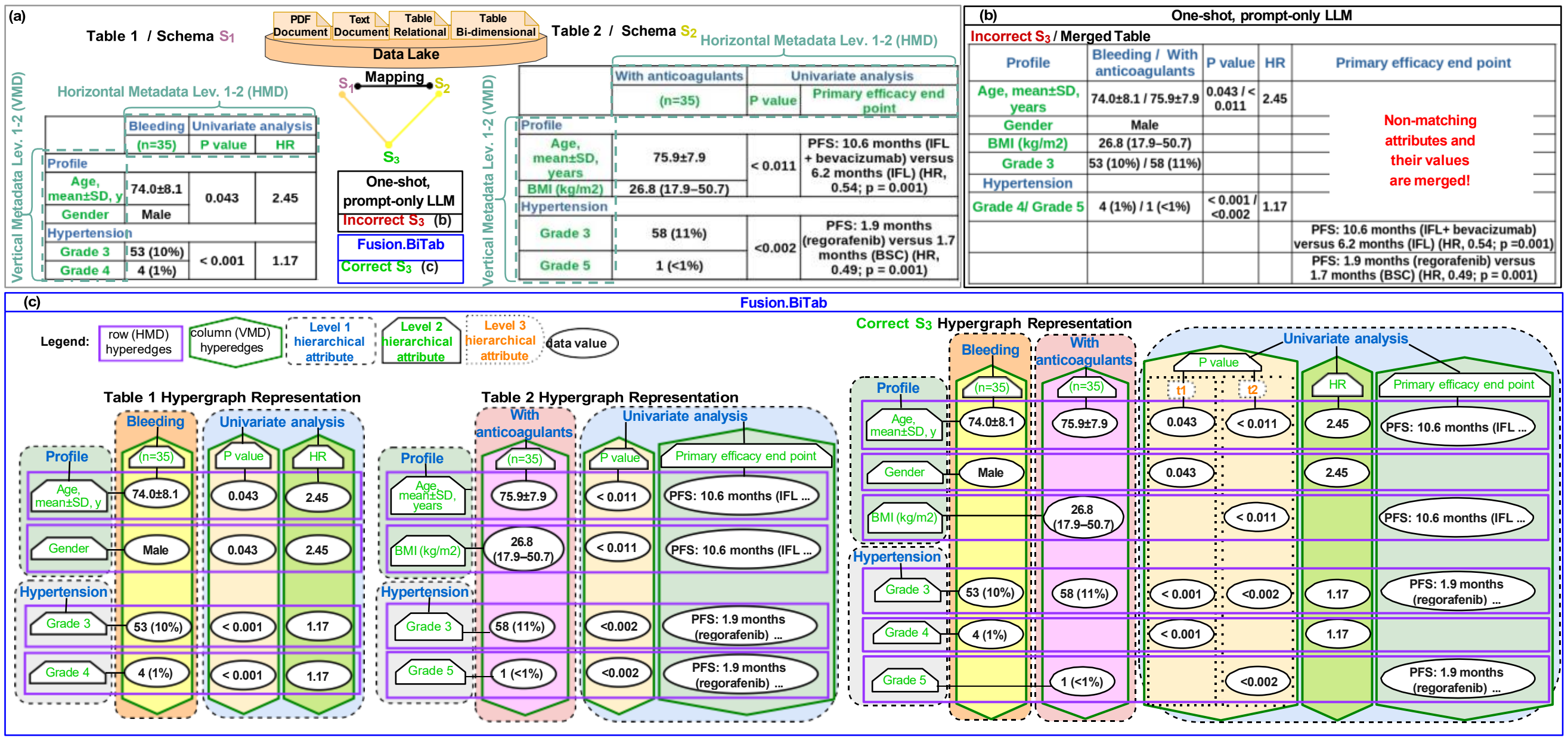

Table 1 / Schema $S_1$

| | Bleeding | Univariate analysis | |
| --- | --- | --- | --- |
| | (n=35) | P value | HR |
| Profile | | | |
| Age, mean±SD, y | 74.0±8.1 | 0.043 | 2.45 |
| Gender | Male | | |
| Hypertension | | | |
| Grade 3 | 53 (10%) | < 0.001 | 1.17 |
| Grade 4 | 4 (1%) | | |

Table 2 / Schema $S_2$

| | With anticoagulants | Univariate analysis | |
| --- | --- | --- | --- |
| | (n=35) | P value | Primary efficacy end point |
| Profile | | | |
| Age, mean±SD, years | 75.9±7.9 | < 0.011 | PFS: 10.6 months (IFL + bevacizumab) versus 6.2 months (IFL) (HR, 0.54; p = 0.001) |
| BMI (kg/m2) | 26.8 (17.9–50.7) | | |
| Hypertension | | | |
| Grade 3 | 58 (11%) | <0.002 | PFS: 1.9 months (regorafenib) versus 1.7 months (BSC) (HR, 0.49; p = 0.001) |
| Grade 5 | 1 (<1%) | | |

(b) One-shot, prompt-only LLM

Incorrect $S_3$ / Merged Table

| Profile | Bleeding / With anticoagulants | P value | HR | Primary efficacy end point |
| --- | --- | --- | --- | --- |
| Age, mean±SD, years | 74.0±8.1 / 75.9±7.9 | 0.043 / < 0.011 | 2.45 | |
| Gender | Male | | | |
| BMI (kg/m2) | 26.8 (17.9–50.7) | | | |
| Grade 3 | 53 (10%) / 58 (11%) | | | |
| Hypertension | | | | |
| Grade 4/ Grade 5 | 4 (1%) / 1 (<1%) | < 0.001 / <0.002 | 1.17 | |
| | | | | PFS: 10.6 months (IFL+ bevacizumab) versus 6.2 months (IFL) (HR, 0.54; p =0.001) |
| | | | | PFS: 1.9 months (regorafenib) versus 1.7 months (BSC) (HR, 0.49; p = 0.001) |

**Figure 1: Bi-dimensional Fusion. (a) Input schemas $S_1$ and $S_2$. (b) Incorrect merge result - $S_3$. (c) Correct $S_3$ generated by `BiTab`.**

LLM-based data-curation systems [2, 11, 12, 49, 50, 63, 64, 83, 90]. However, LLMs are optimized for one-dimensional text and lack explicit mechanisms to distinguish metadata from data semantics in tables, making them struggle with structured Data Fusion. On Bi-dimensional fusion, they exhibit four failures. Structural misinterpretation ($F_1$): processing tables as token streams, LLMs collapse multi-level HMD/VMD hierarchies into flat lists (e.g., Figure 1(b) drops child attributes *(n=35)* and *P-value*). Spurious semantic matching ($F_2$): without grounding, they match by surface form (e.g., *Bleeding→With anticoagulants*, *Grade 4→Grade 5*). Value erasure ($F_3$): even with correct matching, LLMs overwrite or drop cell values during instance-level merge, causing irreversible loss [45]. Context overflow ($F_4$): each cell is identified by an HMD–VMD coordinate pair, so instance-level fusion must process all cells from both input tables, requiring $O((H_1V_1 + H_2V_2)\tau)$ prompt tokens, where $H_k = |S_k^H|$ and $V_k = |S_k^V|$ are the HMD and VMD cardinalities of input table $T_k$, and $\tau$ is the average token cost of representing a cell with its hierarchical context [75]. This quickly exceeds LLM context windows (e.g., 128K tokens), causing $n$ row/column truncations. These failures compound: $F_1$ corrupts structure, amplifying $F_2$ and $F_3$, while $F_4$ worsens all failures as tables grow. Together, they render one-shot, prompt-only LLMs unsuitable for Bi-dimensional fusion (Figure 1(b) illustrates the produced incorrect result; confirmed by our evaluation in §5).

To address challenges $C_1$–$C_3$ and prevent failures $F_1$–$F_4$, we introduce `Fusion.BiTab` (`BiTab` for short), a novel, domain-independent, scalable LLM-based Data Fusion system with native support for Bi-dimensional tables. `BiTab` is powered by scalable LLM-based *Fusion Operators*—Schema Match (SM), Schema Merge (SME), and Instance-level Merge (IME), and a novel *Optimizer* with advanced optimizations (§4.2) targeted to mitigate LLM hallucinations, erasures, and errors when fusing complex structured data at scale. Given a natural language fusion task, the *Optimizer* generates and selects an optimal execution plan comprised of operators and optimizations, compiles this plan into a fully-fledged series of optimized LLM prompts, ultimately yielding highly accurate fusion results that are not achievable through classical relational query optimization alone. *Table* and *LLM Profiles* accumulated over prior runs drive both the Optimizer’s heuristic plan selection and the training of predictive models (§4.3) for cold-start workloads.

Unlike classical solutions, which are domain-specific supervised models with limited generalizability, our operators and optimizations require no task-specific pre-training or labeled training data, and unlike recent monolithic LLM approaches [2, 49, 50, 64, 83, 90], `BiTab` is modular and operator-based. Our main novelty is a *multi-objective* LLM Fusion Optimizer that automatically constructs an optimal fusion plan according to the user-specified optimization preference - *accuracy-*, *cost-*, or *latency*. Then it compiles it into executable LLM code, going well beyond standard prompt engineering. Unlike traditional database optimizers, which optimize a single objective or fixed system-level metrics, it is designed specifically for LLM-based complex tabular data fusion. While some of our optimizations use known formats and technologies, the novelty lies in their specific adaptation for LLM-based architecture as well as for complex Bi-dimensional tables, which was unexplored before. To the best of our knowledge, we are the first to formulate Fusion as an operator-based execution problem, in which table structure, LLM capabilities, and user-defined optimization preference jointly determine an optimal Fusion Plan. We evaluate `BiTab` on 7 datasets across different domains, where it outperforms both SOTA systems and vanilla LLMs. Our contributions are:

- A novel, domain-independent, scalable Data Fusion architecture and system with new LLM-powered *Fusion Operators* supporting complex (semi-)structured data, including Bi-dimensional tables.
- A novel AI-driven multi-objective (accuracy, cost, or latency) Fusion Optimizer with novel optimizations and predictive models

trained on accumulated execution logs, selecting the optimal *Fusion Plans* and mitigating LLM-induced hallucinations [31, 105].

- Novel *Table* and *LLM Profile* data structures that capture core table characteristics and per-LLM/operator runtime metrics, driving fusion optimization and adaptive LLM selection.

## 2 Related Work

Prior systems address heterogeneous data management through polystore architectures [66, 67, 76], parallel JSON ingestion [61], object unification [37], web table clustering [35], and data profiling [36]. While these systems primarily focus on data organization and exploration, foundational integration systems such as Clio [29] and Rondo [55], introduced schema mapping and model management techniques extensively studied for relational tables [4, 5, 38, 53, 68, 69]. In contrast, our approach extends schema matching, schema merging, and instance-level fusion to complex Bi-dimensional tables. Systems such as Magellan [39], DeepMatcher [56], and Ditto [46] employ deep learning or pre-trained LMs for entity matching, but often require labeled data and do not generalize to Bi-dimensional table structures. More recent approaches such as SMAT [101], AdnEV [73], SMUTF [106], and LSM [104] attempt schema matching (SM) using weak supervision or fine-tuning, whereas our approach is unsupervised and uses LLMs off-the-shelf without fine-tuning. Our SM operator is LLM-based and uses generated, configurable prompts with step-by-step instructions, examples, or rules, without requiring pre-training. The model jointly interprets schema labels (names and structures), instance values, and basic unique constraints directly through our *advanced prompt templates and prompt generation algorithm*. A recent survey [22] highlights challenges in LLM-based data integration. We address these with a system-oriented architecture based on modular Fusion Operators. Prior work [33] targets tuple-level integration for relational tables, while other systems focus on data curation, cross-modal querying [12], or rule-based cleaning [96, 103]. In contrast, our framework provides Fusion Operators, an Optimizer, Plans, and Profiling for both relational and Bi-dimensional tables. Recent studies [51, 57, 65, 100, 108] benchmark LLMs for schema and entity matching, while table representation-learning approaches [14, 21, 44, 82, 87, 107] and KG–LLM systems such as CancerKG.ORG [26] focus on structured data understanding and knowledge exploration rather than schema and instance-level fusion of complex Bi-dimensional tables. In contrast, our approach uses general-purpose LLMs with multiple optimizations for complex Data Fusion without domain-specific pre-training or supervision. Recent LLM-based systems [2, 49, 50, 64, 72, 91] provide programming interfaces for designing AI workloads, while others [47, 83, 90, 92], focus on cost optimization via operator-based planning. In contrast, our system introduces modular Fusion Operators, an Optimizer, and Profiling to support relational and Bi-dimensional tables without labeled data or fine-tuning, jointly optimizing *accuracy*, *cost*, and *latency*.

## 3 Definitions

**Def. 1** (Bi-dimensional Table)**.** A *Bi-dimensional table* [75] $T = (S^H, S^V, D)$ is a table, where metadata is hierarchically encoded across both rows and columns. *Metadata* [34] denotes a set of *attributes* or domains of a table, forming a part of the table’s schema [13], and may be represented by one or more rows or columns with *hierarchical* structure (see Figure 1(a)). We refer to row metadata as $S^H$ (*HMD*) and column metadata as $S^V$ (*VMD*). The data $D$ maps each metadata pair $(h_i, v_j)$ with $h_i \in S^H$ and $v_j \in S^V$ to a cell value, i.e., $T(h_i, v_j) = D(h_i, v_j)$. Depth (or level) refers to the number of metadata levels, counted separately for *HMD* and *VMD*.

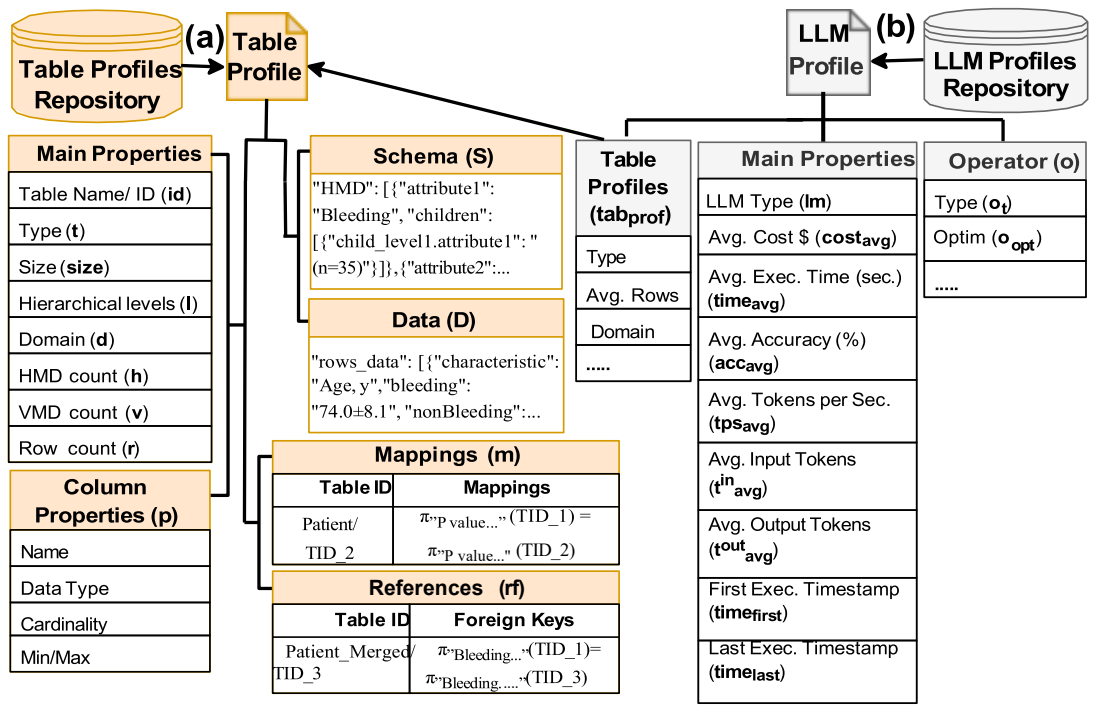

**Figure 2: (a) A Sample Table Profile; (b) A Sample LLM Profile.**

**Def. 2** (Table Hypergraph)**.** We represent $T$ as a *hypergraph* $\mathrm{H}_T = (\mathrm{V}, \mathrm{E})$ [43, 98], where the vertex set $\mathrm{V} = D \cup S^H \cup S^V$ includes data cells $D$, row metadata $S^H$, and column metadata $S^V$ as explicit nodes. The hyperedge set $\mathrm{E}$ is partitioned into three types: (1) for each $h_i \in S^H$, a row hyperedge $e^R_{h_i} = \{h_i\} \cup \{T(h_i, v_j) \mid v_j \in S^V\}$ groups attribute $h_i$ with its corresponding cell values; (2) for each $v_j \in S^V$, a column hyperedge $e^C_{v_j} = \{v_j\} \cup \{T(h_i, v_j) \mid h_i \in S^H\}$ connects $v_j$ to all cell values in its column; and (3) for each parent attribute $q \in S^H \cup S^V$ at metadata level $L$, a hierarchical hyperedge $e^H_q = \{q\} \cup \{c \mid c \in \text{child}(q), c \in S^H \cup S^V\}$ encodes the parent–child relationships across hierarchy levels, where $\text{child}(q)$ denotes the set of child attribute nodes of $q$ in the hierarchy (e.g., *Profile* $\rightarrow$ {*Age*, *Gender*} in Table 1 of Figure 1(a)). The hypergraph directly supports the Fusion Operators and Optimizations: e.g. Schema2JSON serializes it into the nested JSON representation used by the operators and optimizations (see §4.2).

**Def. 3** *Fusion parameters* $\Psi \equiv (o_t, \mathrm{I}, \rho, \mathrm{W})$ specify the operator type $o_t$, the input tables $\mathrm{I} = \{T_1, T_2\}$, the conflict-resolution policy $\rho$, and the user preference $\mathrm{W}$ over *accuracy*, *cost*, or *latency*.

**Def. 4** (Table Profile)**.** A *Table Profile* is a data structure defined as $\mathrm{P}_{\text{Tab}} = (id, t, size, l, h, v, r, d, p, S, D, m, rf)$, where $id$ is a unique identifier; $t$ the table type (relational or Bi-dimensional); $size$ its size in bytes; $l$, $h$, $v$, $r$ the numbers of metadata levels, HMD, VMD, and rows; $d$ the dataset domain; $p$ column properties (name, datatype, cardinality, min/max, etc.); $S$ the schema; $D$ the data (tuples); and $m$, $rf$ the mappings and foreign-key references to other tables accumulated over time (Figure 2(a)).

**Def. 5** (LLM Profile)**.** An *LLM Profile* [32, 74] is a data structure defined as $\mathrm{P}_{\text{LLM}} = (lm, o, tab_{prof}, cost_{avg}, time_{avg}, acc_{avg}, tps_{avg}, t^{in}_{avg}, t^{out}_{avg}, t^{total}_{avg}, time_{first}, time_{last})$, where $lm$ is the LLM (e.g., GPT-5); $o = (o_t, o_{opt})$ pairs a Fusion operator with optional optimizations; $tab_{prof}$ is a set of *Table Profiles*; and $cost_{avg}$, $time_{avg}$, $acc_{avg}$, $tps_{avg}$, $t^{in}_{avg}$, $t^{out}_{avg}$, $t^{total}_{avg}$ are the average cost ($), execution time (s), accuracy (%), throughput (tokens/s), and input/output/total tokens per execution of $o$, while $time_{first}$ and $time_{last}$ bound its execution-log window (Figure 2(b)).

Both $\mathrm{P}_{\text{Tab}}$ and $\mathrm{P}_{\text{LLM}}$ support a set of helper functions $g \in \mathrm{G}$, where each function is defined as $g : \mathrm{A} \rightarrow \mathrm{R}$, with $\mathrm{A}$ denoting the input arguments and R the result. Common functions include Insert, Update, and Delete, which allow adding, modifying, or removing entries from either profile (they take a profile ID as input and return an updated profile).

**Problem Definition** (Bi-dimensional Table Fusion)**.** Given two Bi-dimensional tables $T_1 = (S_1^H, S_1^V, D_1)$ and $T_2 = (S_2^H, S_2^V, D_2)$ and Fusion parameters $\Psi = (o_t, \{T_1, T_2\}, \rho, W)$, compute a merged table $T_3 = (S_3^H, S_3^V, D_3)$ with schema $S_3 = (S_3^H, S_3^V)$ such that: (1) $S_3$ is a *valid merge* of $S_1$ and $S_2$ under $\rho$: every source attribute maps to exactly one attribute of $S_3$ via $map_{13}$ and $map_{23}$, hierarchy levels are preserved, and semantically equivalent attributes are unified; (2) $D_3$ is an integration of $D_1$ and $D_2$ under the correspondences $map_{12}$ that is either conflict-resolved or loss-free. The fusion plan (§4.3) achieves (1)–(2) optimizing the user objective W; the optimizer’s plan-selection objective is formalized in §4.3.

# 4 Architecture and Workflow

As shown in Fig. 3, `BiTab`, consists of four main components: the Query Processor (QP), the Fusion Optimizer, the Fusion Plan (FP), and the LLM Profiler. The workflow (Figure 3) begins with a user-specified fusion task in natural language, along with input tables and optional optimization preferences (Step 1). The QP then constructs a *Table Profile* ($P_{Tab}$) for each input table and stores it in the *Table Profiles* repository (Step 2). Next, it analyzes the fusion task description, derives a structured representation, and selects the appropriate Fusion Operator(s) (Step 3). Based on the user preferences, *LLM Profiles* ($P_{LLM}$), and selected operators, the system generates a *Fusion Plan* (Step 4). The QP, together with the Optimizer, compiles this plan into executable code with corresponding prompts (Step 5), which are submitted to the LLM (Step 6). The resulting fused output is returned to the user (Step 7). Finally, the QP updates $P_{Tab}$ with output statistics, which, together with execution statistics, are used by the *LLM Profiler* to refine $P_{LLM}$ (Step 8). These profiles are continuously updated, enabling learning and improvement.

## 4.1 Query Processor (QP)

The QP receives the input tables, user task description (*specifying how to fuse the input table schemas and data, together with any constraints and the output format*), and fusion parameters $\Psi$ (Def. 2). It infers the table type (relational or Bi-dimensional) [34, 75], attribute types (numerical, text, etc.), table size (number of rows and columns), and other relevant properties, storing them in $P_{Tab}$. The task description is processed by the *Task Translation* module, which employs a rule-based parser (built with off-the-shelf NLP tools e.g., spaCy [79]) to transform the natural language input into a structured fusion specification that identifies the *fusion task type* and any desired optimizations. In our evaluation on representative task descriptions, 950/1000 of the generated fusion specifications were accurate and directly usable by *Fusion Operators (FOs)*. Based on the fusion specification or parameters, the *QP* identifies the most appropriate *FOs* for the task. Each *FO* is associated with a predefined *FO Template*, which contains operator-specific instructions, and a list of all supported optimizations. The *QP* evaluates the user’s optimization preferences (*accuracy, cost, or latency*) and $P_{LLM}$ to construct an optimal *Fusion Plan (FP)* that specifies the execution order of *FOs* and optimizations. Based on this plan, QP utilizes the *Optimizer* and *FO Templates* to generate code, containing prompts

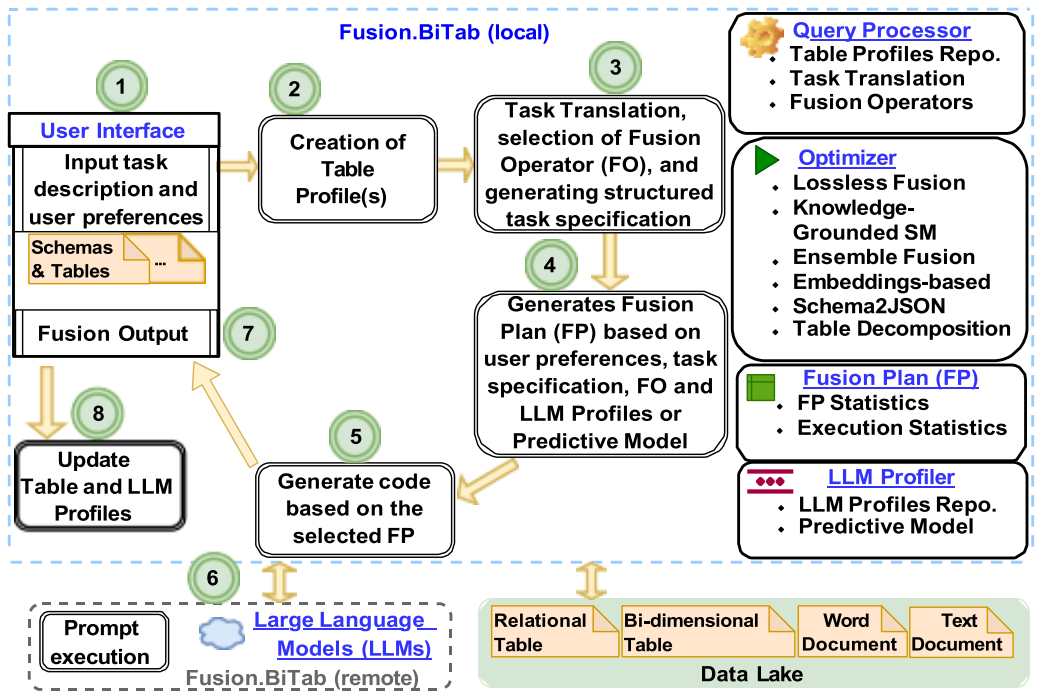

**Figure 3: `BiTab` Architecture and Workflow.**

for execution, each corresponding to a specific *FO* and its associated optimizations.

### 4.1.1 *Table Profile ($P_{Tab}$).*

The *QP* maintains a $P_{Tab}$ (Def. 5) for both the input and the result tables. It utilizes Python libraries (e.g., DataFrame [62], spaCy [79]) to infer and compute table properties, such as the counts and types of rows and columns. $P_{Tab}$ is used to construct and maintain the *LLM Profile* (i.e. $tab_{prof}$ in Def. 4), assists *QP* during code generation (together with *FO Template*), and optimizations (e.g., *HMD*, *VMD*, and row counts used in Context-Bounded Table Decomposition, §4.2). $P_{Tab}$ complements the *LLM Profiler* (§4.3) by assisting to pre-select LLMs according to their context-window limits before the operator-level optimization (e.g., GPT-3.5/Llama 3 for small tables, GPT-5/Claude 4.5 for large ones).

### 4.1.2 *Fusion Operators (FOs).*

We next describe our LLM-powered *FOs*, inspired by Model Management [4, 5, 38, 53, 55, 68, 69].

**Match (SM) Operator.** Takes two schemas $S_1$ and $S_2$ as input and returns a mapping $map_{12}$ between them, i.e., $map_{12} = Match(S_1, S_2)$, where $map_{12}$ is a morphism [4] over $S_1$ and $S_2$. The output mapping $map_{12}$ consists of tuples $(a_i, b_j, \phi_{ij})$, where $a_i \in S_1$, $b_j \in S_2$, and $\phi_{ij}$ represents either an *equality mapping* (attributes are semantically equivalent, e.g., `ZIP` = `PostalCode`) or a *similarity mapping* (attributes are related by a transformation, e.g., concatenation). We distinguish two implementation semantics for the operator: $SM^1$, which uses schema-level information (e.g., attribute names) to identify semantically similar attributes, and $SM^2$, which additionally incorporates instance-level data and constraint-based characteristics, such as data types and values. The operator considers two granularity levels for matching: *element-level* matching, which identifies direct correspondences between individual attributes, and *structure-level* matching, which identifies mappings between composite structures (e.g., nested attribute groupings) that co-occur within the schema hierarchy. The operator emits 1:1, 1:N, and N:1 correspondences (the latter two as similarity mappings), leaves attributes with no confident counterpart unmatched, and flags ambiguous or conflicting-level matches for resolution by the *SME* operator rather than forcing a match.

**Merge (SME) Operator.** Takes two schemas $S_1$ and $S_2$ and a mapping $map_{12}$ (output from the *SM* operator above) between them and returns the merged schema $S_3$ along with two mappings, $map_{13}$ and $map_{23}$ back to the sources, i.e., $\langle S_3, map_{13}, map_{23} \rangle = Merge(S_1, S_2, map_{12})$. For *equality mappings*, a new attribute $c_k \in S_3$ is created, with the name selected from $a_i \in S_1$ or $b_j \in S_2$. For *similarity mappings*, the corresponding transformation (e.g., `Name` =

`concat(FirstName, LastName)`) is applied to generate the new attribute. For unmatched attributes, those not present in $map_{12}$ are moved directly to $S_3$ and added to the appropriate mappings, $map_{13}$ or $map_{23}$. In contrast to the well-defined merge semantics [68] for relational tables, our operator extends these semantics to Bi-dimensional tables. Our system implements *metadata conflict-resolution* functions that adapt classical metadata-based mediating and deciding strategies [6, 58]. These strategies apply to both relational and Bi-dimensional metadata attributes. The system’s default conflict-resolution strategy, similar to Rondo [52], allows the user to specify a mapping direction ($map_{12}$), thereby defining the preferred schema for conflict resolution (e.g. preferred attribute names) in the final result $S_3$.

**Instance-level Merge (IME) Operator.** We define the semantics of the *IME* operator as follows: it takes as input two schemas $S_1$ and $S_2$, their corresponding data instances $D_1$ and $D_2$, and a mapping $map_{12}$ between them. It returns a merged schema $S_3$, merged data $D_3$ conforming to $S_3$, and updated mappings $map_{13}$ and $map_{23}$, such that $\langle S_3, D_3, map_{13}, map_{23} \rangle = IME(S_1, D_1, S_2, D_2, map_{12})$. $S_3$, $map_{13}$, and $map_{23}$ are the same as generated by the *SME* operator.

The merged data $D_3$ consists of a set of key-value pairs, where each key is a pair of metadata attribute names from the two tables and the corresponding values are the cell values from $T_1$ and $T_2$. A metadata attribute pair $(h_i, v_j)$, where $h_i$ is an attribute name in *HMD* and $v_j$ is an attribute name in *VMD* (see Def. 1), uniquely identifies a cell in a table. Let $T_1(h_i, v_j)$ and $T_2(h_i, v_j)$ denote keys identifying corresponding cells in tables $T_1$ and $T_2$, respectively. A transformation function $f_{tr}$ maps these cells to a unified cell value that is incorporated into $D_3$. The instance-level mappings from $S_1$ and $S_2$ to $S_3$ are defined in Eq. 1.

$$\pi_{S_k}\left(cell_{D_k(h_i,v_j)}, f_{tr}\right) = \pi_{S_3}\left(cell_{D_3(h_i,v_j)}\right), \quad k \in \{1,2\} \tag{1}$$

The function $f_{tr}$ may be user-defined or chosen from system-provided options (e.g., *average*, *range*, etc.). By default, our system applies the lossless fusion function $f_{ll}$, preserving the original table values by storing each merged cell in $T_3$ as a nested tuple $\langle t_1, t_2 \rangle$, where $val_1$ and $val_2$ correspond to the values from $T_1$ and $T_2$, respectively:

$$f_{ll}\left(cell_{T_1(h_i,v_j)}, cell_{T_2(h_i,v_j)}\right) = \langle t_1, t_2 \rangle, \text{where } t_1 = cell_{T_1(h_i,v_j)},\ t_2 = cell_{T_2(h_i,v_j)} \tag{2}$$

*Conflict Resolution.* To resolve *data inconsistencies* in the *IME* operator, our system supports a variety of classical instance-based conflict-handling functions (see Table 1 in [58]), such as *min*, *max*, and *avg* for numerical types; *concat* for textual types; *most recent*, which returns the most recent value based on another attribute or rule; *choose depending*, which selects the value in one column that corresponds to a specified value in another column; and others. Importantly, users, as domain experts, can select the most appropriate task-dependent conflict resolution policy, which makes the system flexible and domain-agnostic.

*IME* implements **lossless instance-level integration with optional conflict resolution**. Its default mode is a lossless union that places every source value into the correct cell of the merged Bi-dimensional structure and preserves provenance as $\langle t_1, t_2 \rangle$; the reported *IME* accuracy measures exactly this – whether each source value reaches its correct merged coordinate without loss, duplication, or hallucination, which is precisely what vanilla LLMs fail at ($F_3$). Deciding *which* of two conflicting values is correct is a distinct problem; *IME* supports user-supplied policies $\rho$ (e.g., *avg*, *range*, *most-recent*) for it, but we make no truth-discovery claim and defer its evaluation to future work. Unit normalization and canonicalization [9] is treated as a pre-processing step, prior to applying resolution functions.

## 4.2 Fusion Optimizer

The *Fusion Optimizer* uses the information retrieved from *Table* and *LLM Profiles* to assist the *QP* in creating optimized *FPs* by orchestrating the operator-specific prompt templates, associated optimizations, and LLM selection. The main task of the Optimizer is to apply different optimizations to improve fusion *accuracy*, *cost*, and *latency*, while also mitigating LLM hallucinations [31, 105]. Our optimizations address the four failure types $F_1$–$F_4$ introduced in §1. $F_1$ (structural misinterpretation), where the LLM fails to recognize hierarchical HMD/VMD relationships, is addressed by Schema2JSON ($\text{SM}_{\text{JSON}}$), which makes parent–child dependencies explicit; $F_2$ (spurious semantic matching), where the LLM matches syntactically similar but semantically unrelated attributes, is mitigated by Knowledge-Grounded Matching ($\text{SM}_{\text{KG}}$), which grounds attribute similarity in structured knowledge derived from external knowledge graphs, and by Ensemble Fusion ($\text{SM}_{\text{EF}}$), which reconciles independent runs of the same operator by majority voting; $F_3$ (value erasure), where the LLM drops data values during merge, is prevented by Lossless Fusion ($f_{ll}$, Eq. 2), which forces both source values to be stored in a nested tuple; and $F_4$ (context overflow), caused by tables exceeding the LLM context window, is handled by Context-Bounded Table Decomposition (CBTD, $\text{IME}_{\text{TD}}$), which decomposes large tables into context-sized partitions. Below is a detailed description.

**Schema2JSON ($\text{SM}_{\text{JSON}}$).** Vanilla LLMs perform better on relational tables, but struggle to accurately identify and comprehend the headers of tables with Bi-dimensional hierarchical metadata [34, 75]. $\text{SM}_{\text{JSON}}$ addresses this shortcoming by converting the hierarchical metadata into a structured hierarchical JSON. This transformation preserves the table structure and enables operations to be executed directly on the JSON file, leading to more accurate Data Fusion. This improvement is due to JSON’s explicit structural encoding (e.g., attribute–value pairs, nested hierarchies), which makes parent–child dependencies between metadata elements explicit rather than implicit. Supporting this design choice, [77] also shows that JSON outperforms HTML in structural table understanding tasks.

**Knowledge-Grounded Schema Matching ($\text{SM}_{\text{KG}}$).** Vanilla LLMs often match attributes that are syntactically or semantically unrelated (e.g., “Bleeding” is incorrectly matched with “With anticoagulants” in the merged table shown in Figure 1(b)). To address these inaccuracies, we followed two approaches. The first approach uses predefined prompt templates to prompt the LLM to utilize its implicit knowledge of Knowledge Graph (KG) structures, acquired during pretraining on large-scale corpora, to reason about the semantic relatedness between attributes for schema matching. The second approach explicitly integrates external KGs (e.g., *DBpedia, YAGO* or other) into the *Match* operator (as an optional optimization). For each schema attribute, we query multiple KG via SPARQL endpoints to retrieve the corresponding entity Uniform Resource Identifier (URI) using label matching [19]. We then extract a semantic signature of the entity by computing a vector embedding of its 1-hop neighborhood using RDF2Vec [80]. Each KG is queried in parallel, and the first valid match is used to minimize latency. Semantic similarity between attributes is computed using cosine similarity over their RDF2Vec KG embedding vectors. The resulting KG-based similarity score complements the LLMs predictions, enabling refined filtering and re-ranking of candidate matches. We use this mechanism as an alternative conflict resolution strategy during schema matching, improving robustness when LLM-based predictions are uncertain or inconsistent. This LLM–KG interaction for conflict-aware fusion is one of our methodological advances that extends beyond SOTA LLM-based Fusion and ETL systems.

**Ensemble Fusion (**$\text{SM}_{\text{EF}}$**).** $\text{SM}_{\text{EF}}$ improves schema mapping and merging accuracy through repeated LLM executions and majority voting [94]. Due to the non-deterministic nature of LLM inference, independent executions of the same operator can generate different candidate outputs. The $SM$ and $SME$ operators are each executed independently for $M$ runs (default $M=3$, chosen as an odd number to avoid voting ties). For $SM$, the voting unit is a single correspondence, represented as an ordered pair (source attribute, target attribute). Each pair receives one vote per run in which it appears, and correspondences receiving more than $M/2$ votes are retained. Mutually exclusive predictions, where a source attribute is matched to different targets across runs, are resolved by selecting the target with the highest vote count and discarding alternatives. If no target satisfies the voting threshold, the source attribute remains unmatched. For $SME$, the voting unit is the generated merge decision, and the final merged schema is obtained by selecting the schema elements and relationships with the highest agreement across runs. The computational cost is dominated by $M\times$ LLM executions and grows linearly with $M$, providing a controllable tradeoff between inference cost and accuracy.

**Embedding-Based (**$\text{SM}_{\text{Embed.}}$**).** This optimization uses OpenAI embedding model (*text-embedding-3-large* [59]; which proved more effective than several open-source retrieval embedding models in our experiment) to align semantically similar attributes by computing cosine similarity [42] between their embedding vectors. Given two schemas $S_1$ and $S_2$, we compute a similarity score $\text{Sim}(a_1, a_2)$ for each attribute pair $(a_1 \in S_1, a_2 \in S_2)$. We construct attribute embeddings in two ways: by averaging the embedding of an attribute (e.g., an attribute in *HMD*) with the embeddings of its corresponding column values (SM_AE in Table 2), or by concatenating them into a composite embedding vector per column (SM_CE in Table 2). Based on these similarities, we construct a mapping $map_{12}$ by selecting, for each $a_1 \in S_1$, the attribute $a_2 \in S_2$ with the highest similarity exceeding threshold $\theta$. If no candidate exceeds $\theta$, the attribute remains unmatched. The threshold $\theta = 0.85$ was selected empirically via grid search over $\theta \in \{0.70, 0.75, 0.80, 0.85, 0.90\}$ on the validation set, achieving the best precision–recall trade-off.

**Context-Bounded Table Decomposition (**$\text{IME}_{\text{TD}}$**).** Instance-level fusion of two Bi-dimensional tables producing a *merged* table with $H$ HMD attributes and $V$ VMD attributes requires approximately $H \times V \times \tau$ prompt tokens, where $\tau$ denotes the average number of tokens required to represent a cell together with its hierarchical metadata context. For large tables, this exceeds the LLM context window $C$, causing prompt truncation and value omission [45]. To address this limitation, we introduce *Context-Bounded Table Decomposition (CBTD)*, which partitions the fusion workload along the larger metadata dimension into context-bounded blocks and applies the $IME$ operator independently on each block. When VMD is the larger dimension ($V > H$; in our datasets this typically corresponds to $V > 20$), the table is partitioned along VMD directly; otherwise, we transpose the table so that HMD attributes become the partitioning dimension before decomposition. Only the $IME$ operator is executed by the LLM; transposition, partitioning, and recombination are deterministic local operations implemented in Python.

*Context budget.* A partition containing $B$ VMD attributes requires approximately $H \times B \times \tau$ prompt tokens. To ensure that each partition remains within the LLM context window, it must satisfy $H \times B \times \tau \leq C$, requiring at least $P = \left\lceil \frac{HV\tau}{C} \right\rceil$ partitions. We therefore select $P$ as given in Eq. 3,

$$P = \max \left( \left\lceil \frac{HV\tau}{C} \right\rceil, \left\lceil \frac{V_1 V_2}{\sqrt{V_1 + V_2}} \right\rceil \right), \tag{3}$$

where $V_1$ and $V_2$ denote the VMD cardinalities of the two input tables. The first term guarantees that no prompt exceeds the LLM context window, while the second is a load-balancing heuristic that limits partition width to mitigate long-context degradation [45]. Consequently, each $IME$ invocation satisfies the context constraint, enabling fusion of tables larger than the LLM context window. Since partitions operate on disjoint attribute ranges, they can also be processed in parallel.

*Correctness of recombination.* CBTD partitions the merged VMD attributes into contiguous, non-overlapping index ranges before any LLM invocation. The schema map $map_{12}$ and merged schema are computed once by $SM$ and $SME$ respectively and reused by all partitions, ensuring consistent attribute matching across blocks. Each partition produces output only for its assigned attribute range, and recombination places each result back into its original position in $D_3$. Thus, attribute ordering and HMD hierarchy are preserved, while no attribute or value is duplicated or omitted. Because every attribute belongs to exactly one partition, duplicate detection and conflict resolution remain local to the corresponding partition and cannot create cross-partition inconsistencies. To the best of our knowledge, SOTA systems [34, 51, 55, 75] do not provide context-bounded instance-level fusion for Bi-dimensional tables.

**Algorithm 1** Generate Fusion Plan

```
Input: Preferences (accuracy, cost, latency) W, Fusion Operator o_t, Input Optimization(s) o_opt,
LLM Type llm, Use Predictive Model (boolean) PM
Output: Fusion Plan FP
if W then
    (P_LLM.lm, P_LLM.(o_t, o_opt)) = GetBestOpt(o_t, W, PM)
    FP = GetBestFP(P_LLM.lm, P_LLM.(o_t, o_opt), W, PM)
else if o_opt then
    FP = GetFP(llm, o_t, o_opt, PM)
else
    FP = GetDefaultFP(llm, o_t)
end if
return FP
```

## 4.3 Fusion Plan and LLM Profiler

**Fusion Plan.** A *Fusion Plan (FP)* is an ordered sequence of *FOs* and their corresponding optimization strategies and the selected LLM that specifies how a fusion query is executed. Given user preferences, LLM specifications, and optimization strategies, the *QP* generates an executable *FP* as outlined in Algorithm 1. All helper functions accept a boolean flag $PM$ that determines whether *FP* generation is guided by the predictive model or by historical execution statistics. If the user provides optimization preferences without specifying a configuration, the *QP* invokes GetBestOpt to identify the most suitable LLM and optimization strategy, and then retrieves the corresponding plan via GetBestFP. If the user explicitly specifies an LLM or optimization strategy, GetFP returns the matching plan; if no such plan exists, it generates one. Otherwise, GetDefaultFP produces a default, non-optimized *FP*. Finally, the *QP* translates the selected *FP* into executable prompts for each *FO*.

**LLM Profiler.** The *LLM Profiler* [32, 74] enables adaptive LLM selection by maintaining an *LLM Profile* ($P_{LLM}$, Def. 4) per LLM. At the start of a fusion, the *QP* calls GetBestOpt with the operator type and user objective (*accuracy*, *cost*, or *latency*), which returns the most suitable LLM and *FP* given the current $P_{LLM}$. The selected *FP* is executed and logged; after execution (Step 8, Figure 3) *UpdateProfile* fetches new records by timestamp, recomputes aggregate accuracy, cost, and latency, and refreshes each $P_{LLM}$. Statistics in $P_{Tab}$ are labeled by domain (e.g., Cancer, COVID-19, Finance) to avoid mixing across unrelated domains. This *Select–Execute–Log–Update–Learn* loop builds per-LLM, per-operator, and per-optimization records (Figure 2) that keep the system responsive to evolving LLM behaviors, model updates, and domain shifts.

**Predictive Plan Selection.** The Optimizer selects an *FP* that optimizes the user objective W using predictive models. A candidate *FP* $fp \in \Omega$ represents a possible configuration of *FOs*, optimization strategies, and LLMs, where $\Omega = O_{op} \times O_{opt} \times L$ denotes the finite and enumerable *FP* search space. The Optimizer trains three Random Forest predictors [7] selected after evaluating multiple Machine-learning models and feature representations (omitted due to space constraints). These predictors are trained on a joint feature space constructed from $P_{Tab}$ (e.g., table type, size, HMD/VMD cardinality, and metadata depth) and $P_{LLM}$ (e.g., accuracy, cost, latency, throughput, and token utilization). Each predictor estimates an execution objective for workload $x$ and candidate *FP* $fp$: $\hat{y}^{(\mu)}_{x,fp} = f^{(\mu)}(x, fp)$, where $\mu \in \{\text{accuracy, cost, latency}\}$.

Given W, the Optimizer selects the *FP* that maximizes predicted accuracy or minimizes predicted resource consumption: $fp^* = \arg\max_{fp \in \Omega} \hat{y}^{(\text{acc})}_{x,fp}$ for accuracy-oriented execution, and $fp^* = \arg\min_{fp \in \Omega} \hat{y}^{(\text{cost})}_{x,fp}$ or $fp^* = \arg\min_{fp \in \Omega} \hat{y}^{(\text{lat})}_{x,fp}$ for cost- or latency-oriented execution, respectively. For workloads with explicit resource constraints, where $\beta_{\text{cost}}$ and $\beta_{\text{lat}}$ denote user-specified maximum cost and latency budgets, respectively, plan selection is formulated as $fp^* = \arg\max_{fp \in \Omega} \hat{y}^{(\text{acc})}_{x,fp}$ subject to $\hat{y}^{(\text{cost})}_{x,fp} \leq \beta_{\text{cost}}$ and $\hat{y}^{(\text{lat})}_{x,fp} \leq \beta_{\text{lat}}$.

In our preliminary experiments, we used 3,000 profiles with a 70/30 train–test split. The 900 held-out test set records prevent correlated profiles from appearing across training and evaluation partitions, avoiding information leakage. Evaluation on the held-out set yields Top-1 Plan Accuracies of 0.927, 0.908, and 0.951 for cost-, latency-, and accuracy-oriented plan selection, respectively (see Table 3). We define Top-1 Plan Accuracy as the fraction of the held-out workloads for which the plan selected by the Optimizer exactly matches the "Oracle"'s optimal plan: Top-1 Plan Accuracy = $\frac{1}{N} \sum_{i=1}^{N} 1\left[\hat{fp}_i = fp_i^{\text{oracle}}\right]$, where $N$ is the number of held-out workloads, $\hat{fp}_i$ is the plan selected by the Optimizer, and $fp_i^{\text{oracle}}$ is the candidate plan achieving the best observed objective for workload $i$. As executions accumulate, statistics are appended to $P_{LLM}$ and the models are periodically retrained to remain accurate, adapting to new table types, domain, tasks, and evolving LLM behaviors.

## 5 Experimental Evaluation

We evaluated BiTab and its *Optimizer* on schema matching, schema merge, and instance-level merge using 4 recent SOTA LLMs (GPT-5, Claude 4.5, Llama 3.3, and Mistral). BiTab is also compatible with other LLMs.

**Datasets:** We use 7 large-scale datasets in our experiments. CancerKG [75] includes ≈3.5M tables from cancer-related PubMed articles. CovidKG [75] contains 1.4M tables from 0.82M COVID-19 papers. In both CancerKG and CovidKG, over 40% of tables are Bi-dimensional. Webtables [41] provides ≈1.65M tables from Wikipedia on topics such as magazines, cities, universities, etc. CIUS [23] includes 1,050 tables on crime statistics from the U.S. CIUS database. SAUS [23] contains 1,368 U.S. Census Bureau tables covering finance, crime, agriculture, and health. We also used OMAP, a SM benchmark dataset [101] from the healthcare domain, aligned with the OMOP Common Data Model (CDM) standard [30], containing 121,689 curated matching pairs. The GDC benchmark [71] is a large-scale, heterogeneous collection of cancer-related clinical and genomic data, comprising 10 source–target table pairs.

**Evaluation Setup and Metrics:** For our experiments we sampled 4,000 tables (2,000 relational, 2,000 Bi-dimensional) with overlapping attribute semantics from the datasets discussed above. Tables were randomly selected using schema overlap heuristics (e.g., shared or S-BERT-similar attributes [70]). Here schema overlap does not imply identical schemas; it only ensures minimal semantic relatedness needed to evaluate fusion. The sampled subset (4,000 tables) includes diverse attributes, synonyms, and structural variations, thereby capturing realistic heterogeneity for practical Data Fusion evaluation. The 4,000 tables form 2,000 pairs (1,000 relational, 1,000 Bi-dimensional), and each pair yields one *SM*, one *SME*, and one *IME* evaluation instance. Gold labels were independently annotated by two domain experts with doctoral-level expertise in biomedical data integration; inter-annotator agreement was strong (Cohen's $\kappa \approx 0.87, 0.84, 0.89$ for SM, SME, IME), and the 2.9% of pairs on which they disagreed were referred to a third domain expert for adjudication, who reviewed each disagreement and assigned the final label [40].

We use F1 score as the evaluation metric. For schema matching (SM), a prediction is considered a True Positive (TP) if the predicted attribute pair $(a_i \in S_1, b_j \in S_2)$ exactly matches a pair in the gold-standard mapping. For schema merge (SME), a TP requires that the merged attribute $c_k \in S_3$ appears in the gold-standard merged schema with both the correct attribute name and correct mapping pointers ($\text{map}_{13}$, $\text{map}_{23}$). For instance-level merge (IME), a TP is a cell $T_3(h_i, v_j)$ whose value exactly matches the corresponding cell in the gold-standard merged table, allowing for tuple reordering in the lossless setting. For each task, precision and recall are computed from these counts (TP as above; false positives are predicted items absent from the gold standard; false negatives are missed gold items), and F1 score is reported as their harmonic mean. *Execution time* includes LLM API response and network latency. *Cost* is estimated per API call based on published pricing [48, 60]. All experiments, including LLM baselines with task-specific prompts, were repeated three times to account for LLM stochasticity. Prompt variations are omitted here for space. All hyperparameters and configuration choices, including $\theta = 0.85$, $M = 3$, CBTD heuristics, prompt templates, decomposition thresholds, and Optimizer features, were set empirically on the validation set disjoint from the test/evaluation set; none was tuned on the held-out test data used to report results in the paper.

**Table 1: Average F1 score in % for Fusion Operators (SM, SME and IME) and Optimizer Ablation Study Results.[1]**

| Table Type | LLMs | Schema Match | | | | | | Schema Merge | | | Instance-level Merge | | |
|---|---|---|---|---|---|---|---|---|---|---|---|---|---|
| | | $BSM^1$ | $SM^1$ ($\Delta$) | $SM^1_{KG}$ ($\Delta_{KG}$) | $SM^1_{EF}$ ($\Delta_{EF}$) | $BSM^2$ | $SM^2$ ($\Delta$) | $BME^1$ | SME ($\Delta$) | $SME_{EF}$ ($\Delta_{EF}$) | $BME^2$ | IME ($\Delta$) | $IME_{TD}$ ($\Delta_{TD}$) |
| Relational | GPT | 71.04 | 75.88 (+4.84) | 78.40 (+2.52) | 84.00 (+8.12) | 55.63 | 62.44 (+6.81) | **98.76** | 98.34 (-0.42) | **99.66** (+1.32) | 89.71 | 97.89 (+8.18) | **98.71** (+0.82) |
| | Claude | 81.47 | 97.91 (+16.44) | 89.50 (-8.41) | 91.10 (-6.81) | **76.94** | 78.95 (+2.01) | 92.31 | 92.61 (+0.30) | 98.33 (+5.72) | 92.88 | 94.98 (+2.10) | 95.92 (+0.94) |
| | Llama | 76.54 | 94.59 (+18.05) | 84.30 (-10.29) | **99.42** (+4.83) | 69.48 | 75.94 (+6.46) | 92.41 | 94.86 (+2.45) | 94.86 (+0.00) | 94.76 | 94.43 (-0.33) | 96.71 (+2.28) |
| | Mistral | **97.84** | **98.59** (+0.75) | **97.78** (-0.81) | 98.33 (-0.26) | 72.78 | **89.51** (+16.73) | 97.67 | **98.98** (+1.31) | 96.89 (-2.09) | **98.26** | **99.17** (+0.91) | 97.82 (-1.35) |
| Bi-dimensional | GPT | **88.60** | 93.70 (+5.10) | **98.09** (+4.39) | 97.21 (+3.51) | **78.18** | 97.86 (+19.68) | 89.33 | 92.94 (+3.61) | **99.74** (+6.80) | 42.67 | 52.43 (+9.76) | **97.94** (+45.51) |
| | Claude | 76.66 | 98.45 (+21.79) | 90.40 (-8.05) | 98.68 (+0.23) | 72.33 | 95.37 (+23.04) | **93.58** | 95.64 (+2.06) | 97.20 (+1.56) | 61.26 | 68.29 (+7.03) | 93.37 (+25.08) |
| | Llama | 71.04 | **99.79** (+28.75) | 90.70 (-9.09) | 96.80 (-2.99) | 69.46 | **99.74** (+30.28) | 82.83 | **98.75** (+15.92) | 98.86 (+0.11) | 55.12 | 52.49 (-2.63) | 93.00 (+40.51) |
| | Mistral | 83.33 | 97.53 (+14.20) | 95.40 (-2.13) | **99.82** (+2.29) | 76.18 | 97.26 (+21.08) | 79.57 | 97.78 (+18.21) | 98.02 (+0.24) | **82.63** | **73.89** (-8.74) | 95.80 (+21.91) |

**Table 2: Avg. F1 score (%) for SOTA Fusion Baselines, BiTab Embedding-Based Optimizations and SOTA Benchmark[1].**

| Bi-dimensional Tables | | | Relational Tables | | | | | | | GDC benchmark [71] | | | | | |
|---|---|---|---|---|---|---|---|---|---|---|---|---|---|---|---|
| BSM | BiTab SM_CE | BiTab SM_AE | Rondo [55] | SMAT [101] | SMUTF [106] | BSM | Magneto [51] | BiTab SM_CE | BiTab SM_AE | IsResMat [18] | SimFlooding [54] | COMA++ [3] | Unicorn [85] | Magneto [51] | BiTab SM_AE |
| 59.97 | 61.87 | **77.83** | 55.40 | 68.50 | 67.40 | 81.80 | 85.80 | 94.70 | **97.30** | 25.10 | 25.10 | 28.50 | 33.70 | 48.90 | **64.80** |

Table 1 evaluates three *Fusion Operators* (SM, SME, and IME), their optimizations variants (KG, EF, CBED), and LLM baselines across both relatinal and Bi-dimensional tables. BSM denotes: Base Schema Match prompt, BME: Base Merge prompt, Superscript ‘1’: schema-only input and ‘2’: schema and instance-level input. Subscripts denote optimization type (§4.2). Table 2 compares SOTA baselines with BiTab’s embedding-based optimizations; SM_CE denotes SM Concatenation Embeddings, SM_AE denotes SM Average Embeddings, BSM denotes LLM Baseline for Schema Matching.

**Baselines:** We compare against three distinct classes of baselines, with each comparison targeting a specific component of BiTab. (1) Schema matching: we compare BiTab against classical and learned schema matching systems, including Rondo [55], SMAT [101], SMUTF [106], and Magneto [51], for which directly comparable systems exist (Table 2). (2) Schema merge and (3) Instance-level merge: we use LLM baselines ($BME^1$ and $BME^2$ in Table 1), which represent the strongest directly comparable baselines, as none of the prior system perform these operations over both relational and Bi-dimensional tables. We also evaluated the approach in [63]; however the results are equivalent to our baseline LLM experiment. The SOTA comparison in Table 2 focused on schema matching, while the remaining evaluations assess schema merge, and instance-level merge against the strongest applicable baselines.

**Results:** We evaluated our *FOs* and their supported optimizations on relational and Bi-dimensional tables and compare them against LLM-based baselines. Table 1 reports the corresponding F1 scores. By default, the *FOs* incorporate the *Lossless* and *Schema2JSON* optimizations, while KG, EF, and CBTD are evaluated separately. The $SM_{Embed.}$ optimization applies exclusively to the *SM* operator. We therefore evaluate it separately against SOTA schema matching baselines on relational tables, as existing baselines do not support schema matching over Bi-dimensional tables.

**Schema Match (SM).** The *SM* operator, combined with different optimizations, consistently improves schema matching over *BSM* for most LLMs on relational tables. On Bi-dimensional tables, Llama 3.3 shows the largest gains (up to 30.28%). Notably, including table data reduces F1 score, up to 18.96% for relational and 5.87% for Bi-dimensional tables. One of the reasons is the overlap between data rows and HMD/VMD. Unlike *BSM*, *SM* mitigates this issue by distinguishing VMD and HMD fields (columns $BSM^2$ and $SM^2$ in Table 1). This capability is enabled by our *Schema2JSON* optimization, which accurately encodes Bi-dimensional metadata, allowing attributes to be aligned at the correct semantic level, an ability not supported by prior SOTA (*the core contribution of our SM operator*). A second reason is that table data contain nested and heterogeneous numerical values (e.g., ranges, units, etc.), which bias models toward instance-level patterns and lead to spurious schema alignments.

As shown in Table 2, $SM_{Embed}$ (with a similarity threshold of 0.85, §4.2) consistently outperforms the baseline on both relational and Bi-dimensional tables, achieving a near-perfect F1 score on relational tables due to clearer attribute relationships and more effective semantic alignment. We compared BiTab with SOTA methods from traditional Data Fusion (Rondo [55]) to recent model-driven approaches (SMAT [101], SMUTF [106] and Magneto [51]). SOTA SM methods cannot handle Bi-dimensional tables and achieve only ~56–86% F1 score on relational tables (see Table 2), well below our *SM* operator. On the GDC benchmark [71], BiTab ($SM_{Embed}$) achieves an F1 score of 64.8%, surpassing Magneto (~49%), a SOTA schema matcher, and consistently outperforming prior traditional and supervised approaches reported in [51], including Unicorn [85], COMA++ [3], ISResMat [18], COMA [16], SimFlooding [54], and Distribution [102]. On the OMAP dataset, BiTab outperforms SMAT with an F1 score $\Delta$ of 32.74% (full experimental results omitted due to space constraints).

**Schema Merge (SME).** For relational tables (Table 1), *SME* performs comparably or better, with Llama 3.3 improving F1 score by 2.45%, and Mistral and GPT-5 achieving near-perfect F1 score; however, *SME* adds no benefit for Mistral. On Bi-dimensional tables, *SME* yields substantial gains, 18.45% for Mistral and 16.03% for Llama 3.3, confirming *SME*’s strength in handling diverse schemas.

**Instance-level Merge (IME).** Our *IME* operator outperforms $BME^2$ for most LLMs (see Table 1). On relational tables, Mistral and GPT-5

[1] The best results are in bold, the second-best results are underlined, and the largest delta $\Delta$ is highlighted in red.

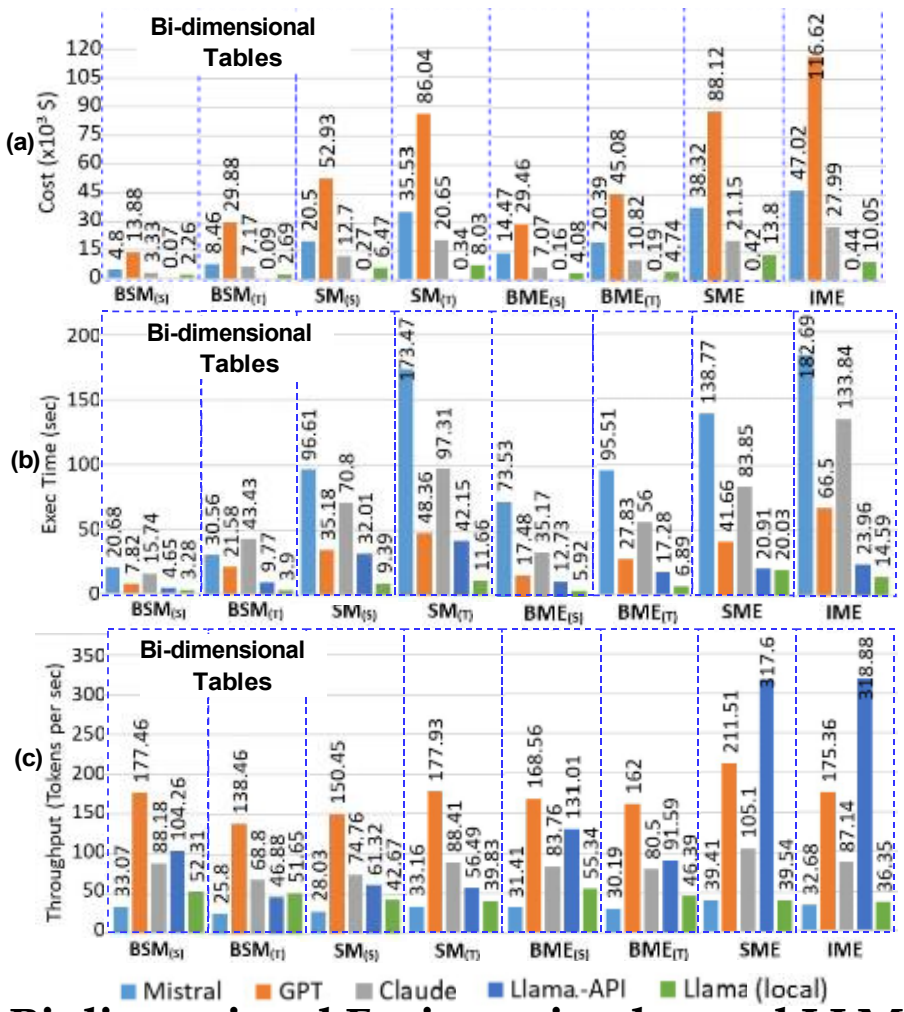

**Figure 4: Bi-dimensional Fusion using learned LLM Profiles.**

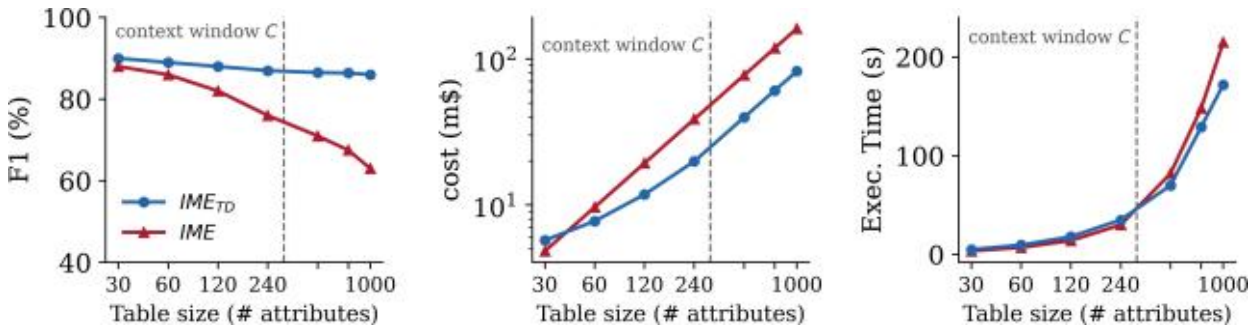

**Figure 5:** $IME_{TD}$ **versus** IME **scalability.**

achieve near-perfect F1, with GPT-5 improving by 8.18%. For Bi-dimensional tables, Mistral peaks at 82.63% with $BME^2$, but drops to 73.89% with *IME*, indicating reduced effectiveness. GPT-5 shows the largest gain (9.76%), while Llama 3.3 and Mistral decline due to *IME*’s high resource demands and reaching context window limits [45]. These caused incomplete outputs when merging Bi-dimensional tables with many VMD/HMD attributes. To address this, we apply *CBTD* (see $IME_{TD}$ in Table 1), which keeps each call within the context window. This enables GPT-5 to reach 97.94% F1 (+55.24%), with Claude 4.5, Llama 3.3, and Mistral also 93–96%. *CBTD* scales linearly with the number of partitions ($P$) i.e. cost is $P$ times that of a single *IME* run. While it increases cost, it grows only linearly and yields substantial gains in fusion accuracy. Among optimizations, *Schema2JSON* is the cheapest, whereas *Ensemble Fusion* is the most expensive; its cost also grows linearly with the number of iterations.

**Scalability.** $IME_{TD}$ scales fusion to large tables (up to 1K attributes in our experiments) by decomposing along VMD/HMD cardinalities. With GPT-5 it improves F1 by up to 55.24% on large tables. On relational tables from the GDC benchmark [71], which includes a target table with 735 attributes and source tables ranging from 16–179 attributes, *IME* with *Schema2JSON* achieves 67.5% F1, improving to 86.4% with *CBTD*. On the CancerKG dataset, consisting of Bi-dimensional tables with HMD cardinalities from 2–11 and VMD from 2–56, *IME* with *Schema2JSON* achieves 61.67% F1, increasing to 84.97% with *CBTD* (see Figure 5).

**LLM Profiler.** The *LLM Profiler* selects the best LLM based on execution history. E.g., if accuracy is the target (Table 1), Mistral is optimal for the *SME* task; for lower cost or execution time, Llama 3.3 is preferred. Figure 4 illustrates key fusion metrics ((a) *Cost*, (b) *Execution time*, and (c) *Throughput*) for Bi-dimensional tables. BSM denotes: Base Schema Match prompt, BME: Base Merge prompt,

**Table 3: Fusion Plan Predictive Model Evaluation.**

| **Metrics** | **Cost ($)** | | | **Accuracy (%)** | | | **Latency (min.)** | | |
|---|---|---|---|---|---|---|---|---|---|
| **Model** | **RF** | **XGB** | **LSTM** | **RF** | **XGB** | **LSTM** | **RF** | **XGB** | **LSTM** |
| **MAE** | **0.0002** | 0.0003 | 0.0016 | **0.0897** | 0.0922 | 0.2919 | **0.1994** | 0.2040 | 0.3487 |
| $\mathbf{R^2}$ | **0.9767** | 0.9351 | -0.8577 | **0.7128** | 0.6715 | -0.0174 | **0.7855** | 0.6572 | -0.0545 |
| **Top-1 Plan Acc.** | **0.9270** | 0.8959 | 0.5070 | **0.9510** | 0.8799 | 0.6310 | **0.9080** | 0.7858 | 0.4625 |

**Table 4: BiTab Optimized Fusion vs. Typical LLM Choices.**

| **Fusion Plan** | **Accuracy (%)** | **Cost ($)** | **Time (sec.)** |
|---|---|---|---|
| Always GPT-5 | 67 | 0.0428 | 22.35 |
| Always cheapest/fastest LLM | 62 | 0.00053 | 9.405 |
| **BiTab** | 98 | 0.06 | 30.15 |

**Table 5: Fusion Operators Ablation Study; F1 score in %[1].**

| **LLMs** | $\textbf{BiTab}_{-SM}$ | $\textbf{BiTab}_{-SME}$ | $\textbf{BiTab}_{-IME}$ | **BiTab** |
|---|---|---|---|---|
| GPT | 61.50 | 47.50 | 57.00 | **97.94** |
| Claude | 86.40 | 52.40 | 43.90 | 93.37 |
| Llama | 48.60 | 41.10 | 38.60 | 93.00 |
| Mistral | 50.20 | 63.70 | 55.20 | 95.80 |

Subscript ‘S’: schema-only, ‘T’: schema and instance-level input. Llama 3.3 was run locally on a single NVIDIA V100 GPU, with costs estimated using standard Google Cloud pricing [24].

**Predictive Modeling.** We compare three predictors, Random Forest (RF), XGBoost, and LSTM [7, 10, 25], for the plan-selection setup of §4.3, evaluated with MAE [97], $R^2$ [99] on the predicted objective values. To evaluate plan selection, we report Top-1 Plan Accuracy (Table 3). RF is best across all metrics (lowest MAE, highest $R^2$ and Top-1 Plan Accuracy), XGBoost slightly worse but consistent, and LSTM weakest; we therefore adopt RF in the *LLM Profiler* for cold-start *FP* recommendation. Overall, the Optimizer recovers the "Oracle" optimal plan for 92.7%, 90.8%, and 95.1% of held-out workloads for cost-, latency-, and accuracy-targeted optimization.

**Typical LLM Choices:** Table 4 compares the BiTab’s optimized execution against fixed fusion plan choices using GPT-5 or the cheapest/fastest LLM (Llama in both cases). BiTab achieves substantially higher accuracy (98% F1) than always GPT-5 (67%) or the cheaptest/fastest LLM (62%), with moderate cost and latency increase. In Table 4 Accuracy is mean F1 (%); Cost is mean $ per workload; Time is mean execution time (sec.) per workload, averaged across the evaluation tasks.

**Ablation Study:** The contribution of individual optimizations is measured separately in Table 1 ($SM_{KG}$, $SM_{EF}$, $IME_{TD}$ columns). Here we conduct an ablation to verify that each *Fusion Operator* is load-bearing in the end-to-end pipeline, replacing each in turn with a baseline LLM prompt: $\text{BiTab}_{-SM}$, $\text{BiTab}_{-SME}$, $\text{BiTab}_{-IME}$. This measures the contribution of the operators. From the results in Table 5, removing *SM* leads to a drop in F1 of up to 45.6% (Mistral), removing *SME* decreases F1 by up to 51.9% (Llama 3.3), and removing *IME* results in an F1 drop of up to 54.4% (Llama 3.3). These drops confirm that no operator or optimization can be replaced by prompting alone, demonstrating that the three-operator decomposition + optimizations is superior to the monolithic prompt.

## 6 Conclusion

We described BiTab, a scalable, domain-independent Data Fusion system for complex (semi-)structured data. It introduces novel *Fusion Operators* and *Optimizations* that enable fusion of Bi-dimensional tables at scale and reduce LLM-induced hallucinations. Unlike existing systems that primarily optimize cost [2, 49, 50, 64, 83, 90], BiTab is multi-objective, i.e. optimizes accuracy, cost, or latency.

## Ethical Considerations

All experiments in this paper are conducted on publicly available datasets, and we do not foresee significant negative societal implications from the results reported here. BiTab is, however, intended for broader use on medical, financial, and government data, where similar fusion tasks may involve regulated or personally identifiable information; our default pipeline submits table content to third-party LLM APIs, which may be unsuitable in such settings. We recommend BiTab’s local-LLM deployment option [89] or de-identifying sensitive data whenever feasible to preserve data privacy [15, 84, 86], together with human review of fused output before use in consequential decisions, for any sensitive real-world applications.